\newif\iffinalcompile
\finalcompilefalse
\newif\ifshowinstructions
\showinstructionsfalse

\documentclass[12pt,a4paper]{article}

\usepackage[T1]{fontenc}
\usepackage[utf8]{inputenc}
\usepackage{textcomp}
\usepackage{float}
\usepackage{booktabs}
\IfFileExists{carlito.sty}{%
  \usepackage[sfdefault]{carlito}
  
}{%
  \usepackage{lmodern}
}
\usepackage{xcolor}
\usepackage{tikz}

\usepackage{xcolor}
\usepackage{tikz}

\usetikzlibrary{
    arrows.meta,
    positioning,
    shapes.geometric,
    fit,
    backgrounds,
    calc
}

\usepackage{amsmath,amssymb}
\usepackage[margin=1in]{geometry}
\usepackage{graphicx}
\usepackage{xcolor}
\usepackage{booktabs}
\usepackage{tabularx}
\usepackage{array}
\usepackage{longtable}
\usepackage{calc}
\usepackage{etoolbox}
\usepackage{soul}
\usepackage{fvextra}
\usepackage{chngcntr}
\usepackage{fancyhdr}
\usepackage{lineno}
\usepackage{microtype}
\usepackage{graphicx}
\usepackage{tikz}
\usetikzlibrary{positioning,calc,arrows.meta}

\PassOptionsToPackage{hyphens}{url}
\IfFileExists{xurl.sty}{\usepackage{xurl}}{\usepackage{url}}
\usepackage[
  unicode,
  colorlinks=true,
  linkcolor=blue,
  citecolor=blue,
  urlcolor=blue
]{hyperref}
\usepackage{bookmark}
\IfFileExists{footnotehyper.sty}{%
  \usepackage{footnotehyper}
}{%
  \usepackage{footnote}
}
\makesavenoteenv{longtable}

\hypersetup{
  pdfcreator={pdfLaTeX},
  pdftitle={A Categorized Biomedical Imaging Phrase Dataset for Interpretable Vision-language Modeling}
}

\IfFileExists{parskip.sty}{%
  \usepackage{parskip}
}{%
  \setlength{\parindent}{0pt}
  \setlength{\parskip}{6pt plus 2pt minus 1pt}
}
\newcolumntype{L}[1]{>{\raggedright\arraybackslash}p{#1}}
\newcolumntype{C}[1]{>{\centering\arraybackslash}p{#1}}

\makeatletter
\patchcmd\longtable{\par}{\if@noskipsec\mbox{}\fi\par}{}{}
\makeatother

\iffinalcompile
  \IfFileExists{logo.png}{%
    \fancyhead[C]{%
      \includegraphics[height=0.55cm,keepaspectratio]{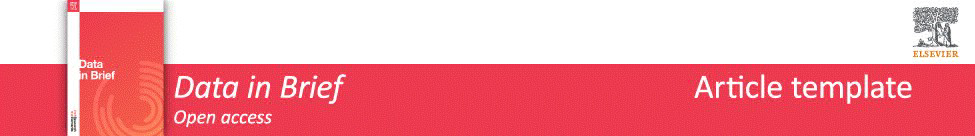}%
    }
  }{}
\fi

\newcommand{\promptinput}[1]{%
  \IfFileExists{#1}{%
    \VerbatimInput[
      fontsize=\small,
      breaklines=true,
      breakanywhere=true,
      breaksymbolleft={},
      breaksymbolright={},
      breaksymbolsepleft=0pt,
      breaksymbolsepright=0pt,
      frame=single,
      framesep=2mm,
      tabsize=2
    ]{#1}%
  }{%
    \noindent\fbox{%
      \parbox{0.94\linewidth}{%
        Prompt file not found: \texttt{\detokenize{#1}}%
      }%
    }%
  }%
}

\author{}
\date{}

\begin{document}

\begin{flushright}
\end{flushright}

\section{ARTICLE INFORMATION}\label{article-information}

\textbf{Article title}


A Biomedical Text Corpora Dataset for Interpreting Clinical Vision-Language Models

\textbf{Authors}

\emph{Jiemin Liang$^{1}$, Corey Miller$^{2,3}$, Yiming Xiao$^{1}$*}

\textbf{Affiliations}

\emph{$^{1}$Department of Computer Science and Software Engineering, Concordia University, Montreal, Canada\\
$^{2}$Jewish General Hospital, Montreal, Canada\\
$^{3}$Faculty of Medicine, McGill University, Montreal, Canada
}

\textbf{Corresponding author's email address and Twitter handle}

\emph{yiming.xiao@concordia.ca}

\textbf{Keywords}

Natural Language Processing; Visual-Language Model; Biomedical Imaging; Semantic Annotation; Explainable Artificial Intelligence

\textbf{Abstract}

Vision-language models (VLMs) are increasingly applied in biomedical imaging. However, their opaque internal representations hinder transparency and interpretability in clinical contexts. Recent explainable AI techniques, such as TextSpan interpret VLM components using concise descriptive phrases, yet existing corpora lack the breadth of domain-specific terminology necessary to represent biomedical imaging concepts. To address this limitation, biomedical imaging phrases were compiled from four complementary sources: RadLex, Radiology Objects in Context Version 2 (ROCOv2), POCUS Atlas descriptions, and MIMIC-CXR reports. Dataset construction included removal of exact and semantic duplicates, category-relevance assessment by three large language models, recategorization, and manual quality control. The resulting dataset comprises 2,750 concise phrases, each annotated with one of nine validated semantic-category labels. This domain-specific vocabulary facilitates interpretation of biomedical VLM representations, supports concept-based retrieval and annotation, and advances research on transparent medical artificial intelligence systems.

\section{}\label{section}

\section{SPECIFICATIONS TABLE}
\label{specifications-table}

\begingroup
\renewcommand{\theHtable}{specifications-table}

\begin{longtable}[]{@{}
  >{\raggedright\arraybackslash}p{(\columnwidth - 2\tabcolsep) * \real{0.2010}}
  >{\raggedright\arraybackslash}p{(\columnwidth - 2\tabcolsep) * \real{0.7990}}@{}}
\toprule\noalign{}
\endhead
\bottomrule\noalign{}
\endlastfoot
\textbf{Subject} & \ul{Computer Sciences} \\
\textbf{Specific subject area} & 
Biomedical natural language processing, Explainable Artificial Intelligence \\
\textbf{Type of data} & Plain-text corpus, CSV table \\
\textbf{Data collection} & 
Descriptions of medical images and findings were collected from RadLex, Radiology Objects in Context Version 2
(ROCOv2), the POCUS Atlas, and
chest radiography reports linked to MIMIC-CXR identifiers. Python and Qwen2.5:7B via Ollama version 0.32.1 were
used to extract concise, visually grounded phrases and assign them to
nine semantic categories. \\
\textbf{Data source location} & 
Institution: Concordia University

City: Montreal

Country: Canada \\


\textbf{Data accessibility} & 
Repository name: Open Science Framework (OSF)

Data identification number: \emph{10.17605/OSF.IO/M4FYH}

Direct URL to data: \emph{\href{https://osf.io/m4fyh}{\ul{https://osf.io/m4fyh}}}.

\\


\textbf{Related research article} & none \\
\end{longtable}

\addtocounter{table}{-1}
\endgroup

\section{VALUE OF THE DATA}\label{value-of-the-data}

\begin{itemize}
\item
   The dataset comprises a curated collection of phrase-level biomedical imaging concepts, systematically organized into nine semantic categories: Anatomy,  Contrast \& Signal/Density, Imaging Modality, Measurement \& Geometry, Pathology \& Disease Entity, Shape \& Morphology, Spatial Localization,  Texture \& Pattern, and View \& Orientation.
\item
   The semantic-category labels facilitate TextSpan-style analysis of vision-language 
model components by grouping candidate phrases into clinically meaningful 
concept types. This organization supports interpretation of attention heads and 
other internal representations in terms of biomedical imaging semantics.
\item
   The corpus serves as a domain-specific set of candidate text concepts for 
interpreting biomedical vision-language models, particularly within explainable AI 
workflows that compare image representations with descriptive medical phrases.
\item
  The dataset supports researchers in medical imaging, biomedical natural 
language processing, multimodal learning, information retrieval, and explainable AI 
through concept-based model interpretation, phrase-level annotation, prompt 
development, and semantic similarity analysis.
\end{itemize}

\section{BACKGROUND}\label{background}

Vision-language models (VLMs) are increasingly used in biomedical imaging; however,
the internal representations of biomedical VLMs are often challenging to interpret in clinically
meaningful terms. Explainable Artificial Intelligence (XAI) methods,  such as TextSpan~\cite{gandelsman2024interpreting}, compare individual model components, including attention heads, with candidate text concepts (e.g., colors and shapes) to identify phrases that may describe the visual information encoded by the model. In biomedical contexts, this approach requires candidate phrases that accurately reflect the specialised vocabulary of clinically relevant imaging concepts rather than generic natural-image terminology. Although existing biomedical textual resources provide useful
terminology in the form of ontology terms, image captions, ultrasound descriptions, and radiology reports, these sources differ in structure, modality coverage, and linguistic style. In addition, they are not organized as a unified set of phrase-level concepts suitable for interpreting biomedical vision-language models. Finally, although a previous study intends to generate biomedical text corpora with LLMs \cite{CLIP-SVD}, the quality can be limited due to the issues, including hallucination and clinical correctness. To address this gap, a curated dataset of radiological phrases was developed based on textual resources from RadLex~\cite{rsna_radlex}, Radiology Objects in Context Version 2 (ROCOv2)~\cite{ruckert2023rocov2dataset,ruckert2024rocov2}, the POCUS Atlas~\cite{pocusatlas}, and chest radiography reports linked to MIMIC-CXR identifiers~\cite{johnson2024mimiccxrdataset,johnson2019mimiccxr}. The phrases underwent semantic categorization, duplicate screening,
relevance assessment, recategorization, and expert review.

\section{DATA DESCRIPTION}\label{data-description}

The dataset comprises 2,750 biomedical imaging phrases. Each record consists of three variables: a curated biomedical imaging phrase, one of nine semantic-category labels, and a source label, as shown in Table~\ref{tab:dataset_variables}. 

\begin{table}[htbp]
    \centering
    \caption{Variables included in the dataset}
    \label{tab:dataset_variables}

    \begin{tabularx}{\textwidth}{
        >{\raggedright\arraybackslash}p{0.16\textwidth}
        >{\raggedright\arraybackslash}p{0.18\textwidth}
        >{\raggedright\arraybackslash}X
        >{\raggedright\arraybackslash}p{0.17\textwidth}
    }
        \toprule
        Variable & Data type & Description & Example \\
        \midrule

        \texttt{phrase} &
        Text &
        Curated biomedical imaging phrase retained after the extraction and curation workflow. &
        abdominal aorta \\

        \texttt{category} &
        Categorical text &
        One of the nine semantic categories assigned according to the phrase’s primary explicit meaning. &
        Anatomy \\

        \texttt{source} &
        Categorical text &
        Source collection from which the phrase was derived. &
        POCUS \\

        \bottomrule
    \end{tabularx}
\end{table}
The \textit{phrase} variable represents the primary textual unit of the dataset, with each entry corresponding to a concise biomedical imaging concept. The \textit{category} variable assigns each phrase to a single semantic category based on its primary explicit meaning. Definitions of the nine semantic categories are provided in Table~\ref{tab:semantic_schema}. The \textit{source} variable identifies the source collection from which each phrase was derived. The four source labels and their principal imaging-modality coverage are summarized in Table~\ref{tab:source_modality}. Imaging-modality coverage is reported at the source level because the dataset does not assign a unique modality to each phrase, and some phrases are applicable across multiple imaging modalities.

\begin{table}[htbp]
    \centering
    \caption{Nine-category semantic schema used in the dataset}
    \label{tab:semantic_schema}
    \small

    \begin{tabularx}{\textwidth}{
        >{\raggedright\arraybackslash}p{0.27\textwidth}
        >{\raggedright\arraybackslash}X
    }
        \toprule
        \textbf{Semantic category} &
        \textbf{Definition} \\
        \midrule

        Anatomy &
        Identifies an anatomical structure, organ, vessel, tissue, bone, muscle, nerve, body region, or anatomical component that can be shown or referenced in a biomedical image. \\

        Contrast \& Signal/Density &
        Describes visible brightness, attenuation, echogenicity, signal intensity, enhancement, opacity, lucency, or density differences in an image. \\

        Imaging Modality &
        Identifies the imaging technology, acquisition technique, hardware, or image-producing method used to generate the biomedical image. \\

        Measurement \& Geometry &
        Describes visible or image-derived measurement concepts and dimensional properties, including size, thickness, diameter, caliber, length, area, volume, distance, angle, proportion, spacing, and dimensional change. \\

        Pathology \& Disease Entity &
        Identifies an abnormal finding, lesion, disease, injury, pathological process, or clinically meaningful abnormal structure visible or referenced in an image. \\

        Shape \& Morphology &
        Describes the visible form, contour, margin, boundary, configuration, silhouette, or named structural appearance of an object or imaging finding. \\

        Spatial Localization &
        Describes where a structure, lesion, finding, or visible feature is located within the body, within an anatomical region, relative to another structure, or within the image field. This includes standalone locational phrases that consist of a preposition or positional term plus an anatomical reference. \\

        Texture \& Pattern &
        Describes the internal visual organization, repeated appearance, architectural arrangement, material pattern, surface texture, internal layering, or visibly structured imaging artifact within a structure or image region. \\

        View \& Orientation &
        Describes the imaging plane, projection, acquisition direction, probe orientation, anatomical viewing direction, or displayed orientation. \\

        \bottomrule
    \end{tabularx}
\end{table}

\begin{table}[htbp]
    \centering
    \caption{Source and imaging-modality coverage of the dataset}
    \label{tab:source_modality}
    \begin{tabularx}{\textwidth}{
        >{\raggedright\arraybackslash}p{0.13\textwidth}
        >{\raggedright\arraybackslash}p{0.29\textwidth}
        >{\raggedright\arraybackslash}X
    }
        \toprule
        \textbf{Source label} &
        \textbf{Source material} &
        \textbf{Imaging-modality coverage} \\
        \midrule

        RadLex &
        Radiology terminology and ontology concepts &
        Modality-independent radiology terminology; no modality-specific filtering \\

        ROCOv2 &
        Medical-image captions &
        Angiography, CT, MRI, PET, OCT, ultrasound (including UBM), X-ray, and combined modalities \\

        POCUS &
        Point-of-care ultrasound descriptions &
        Ultrasound / Point-of-care ultrasound \\

        CXR &
        MIMIC-CXR radiology reports &
        Chest radiography (X-ray) \\

        \bottomrule
    \end{tabularx}
\end{table}

Table~\ref{tab:category_distribution} presents category-specific descriptive statistics for the final dataset, including the number of phrases and the average pair-wise BERTScore F1 ~\cite{bertscore} within each semantic category. Among the categories, Anatomy leads the count for the number of phrases. The average pair-wise BERTScore F1 serves as a descriptive metric for assessing semantic similarity among phrases in each category. For each category, BERTScore F1 was calculated for every unique pair of phrases using BERT-base-uncased representations from the 12th Transformer layer, without inverse document frequency (IDF) weighting or baseline rescaling. The slow tokenizer was used. Self-comparisons were excluded, and each unordered pair was counted only once. The reported value is the arithmetic mean of these pair-wise F1 scores in the range of [0,1], with lower values representing higher phrase diversity.

\begin{table}[htbp]
    \centering
    \caption{Within-category BERTScore F1 results for the dataset}
    \label{tab:category_distribution}
    \small

    \begin{tabularx}{\textwidth}{
        >{\raggedright\arraybackslash}X
        >{\centering\arraybackslash}p{0.20\textwidth}
        >{\centering\arraybackslash}p{0.27\textwidth}
    }
        \toprule
        \textbf{Semantic category} &
        \textbf{Number of phrases} &
        \textbf{Average pairwise BERTScore F1} \\
        \midrule

        Anatomy & 683 & 0.4349 \\
        Contrast \& Signal/Density & 133 & 0.4347 \\
        Imaging Modality & 167 & 0.4674 \\
        Measurement \& Geometry & 381 & 0.4529 \\
        Pathology \& Disease Entity & 323 & 0.4054 \\
        Shape \& Morphology & 346 & 0.4201 \\
        Spatial Localization & 294 & 0.4057 \\
        Texture \& Pattern & 168 & 0.4306 \\
        View \& Orientation & 255 & 0.4533 \\

        \bottomrule
    \end{tabularx}
\end{table}

\section{EXPERIMENTAL DESIGN, MATERIALS AND METHODS}\label{experimental-design-materials-and-methods}

The dataset was constructed using a seven-stage workflow facilitated by large language models (LLMs) as illustrated in Figure~\ref{fig:dataset-workflow}. Each stage in the figure corresponds to a specific subsection. Stages 1 to 4a were performed independently for each of the four source-specific datasets. The datasets were then merged for Stage 4b, after which subsequent processing was conducted on the consolidated dataset, with Stages 5 and 6 applied by semantic category and Stage 7 applied to flagged phrases that require human expert review. The operations for each stage are described below:

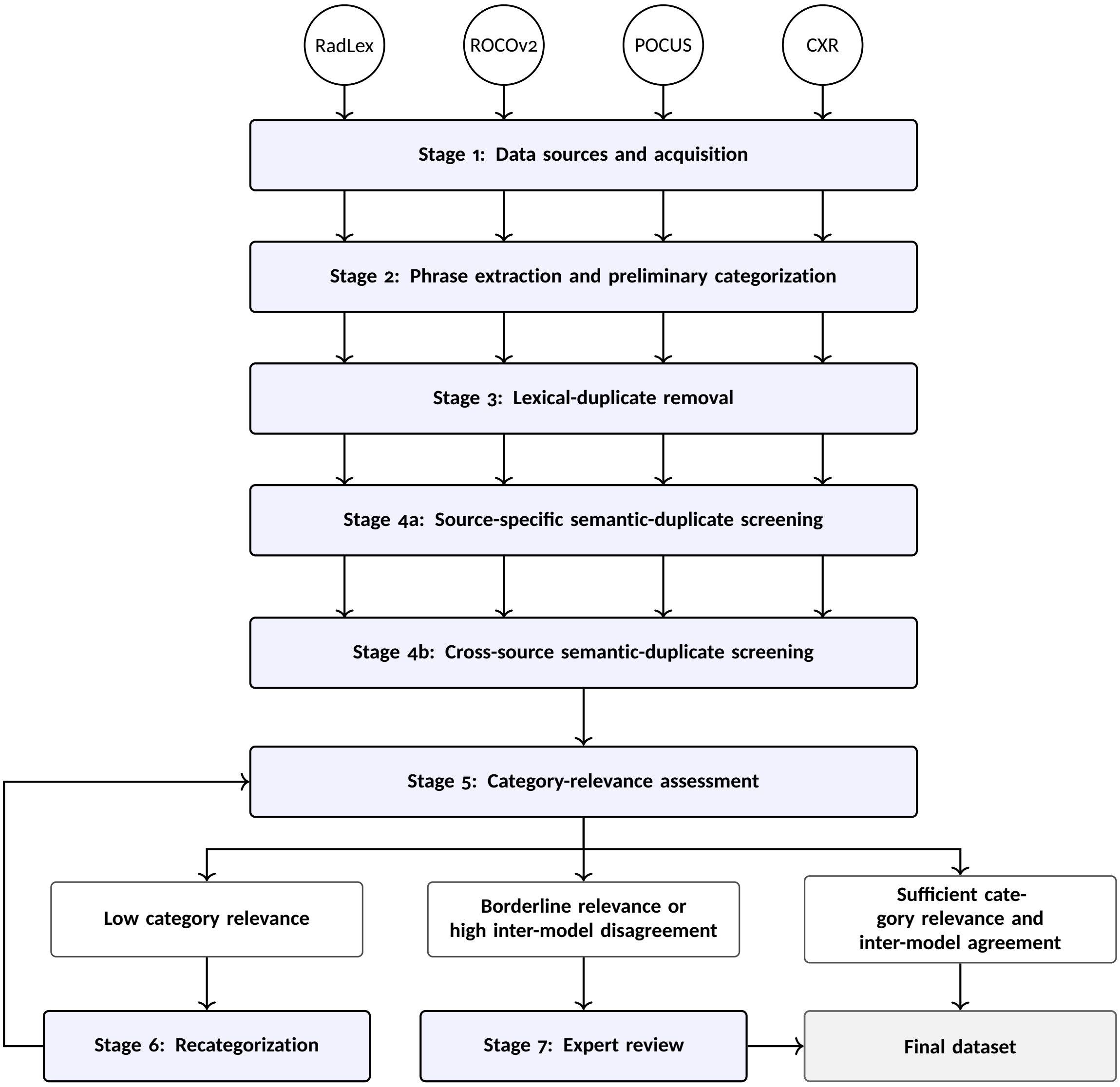
\begin{figure}[!ht]
    \centering

    \resizebox{0.95\textwidth}{!}{%
    \begin{tikzpicture}[
        font=\scriptsize,
        source/.style={
            circle,
            draw=black,
            line width=0.7pt,
            fill=white,
            minimum size=11mm,
            align=center,
            inner sep=1pt
        },
        stage/.style={
            rectangle,
            rounded corners=2pt,
            draw=black,
            line width=0.8pt,
            fill=blue!5,
            minimum width=9.2cm,
            minimum height=0.97cm,
            text width=8.0cm,
            align=center,
            inner xsep=6pt,
            inner ysep=5pt
        },
        branch/.style={
            rectangle,
            rounded corners=2pt,
            draw=black!70,
            line width=0.6pt,
            fill=white,
            minimum width=4.3cm,
            minimum height=1.03cm,
            text width=3.7cm,
            align=center,
            inner xsep=4pt,
            inner ysep=4pt
        },
        terminal/.style={
            rectangle,
            rounded corners=2pt,
            draw=black!60,
            line width=0.7pt,
            fill=gray!10,
            minimum width=4.3cm,
            minimum height=0.97cm,
            text width=3.7cm,
            align=center,
            inner xsep=5pt,
            inner ysep=5pt
        },
        arrow/.style={
            ->,
            line width=0.8pt
        }
    ]


    \node[source] (src1) at (-3.3,0) {RadLex};
    \node[source] (src2) at (-1.1,0) {ROCOv2};
    \node[source] (src3) at ( 1.1,0) {POCUS};
    \node[source] (src4) at ( 3.3,0) {CXR};


    \node[stage] (stage1) at (0,-1.52) {
        \textbf{Stage 1: Data sources and acquisition}
    };

    \node[stage] (stage2) at (0,-3.20) {
        \textbf{Stage 2: Phrase extraction and preliminary categorization}
    };

    \node[stage] (stage3) at (0,-4.88) {
        \textbf{Stage 3: Lexical-duplicate removal}
    };

    \node[stage] (stage4a) at (0,-6.56) {
        \textbf{Stage 4a: Source-specific semantic-duplicate screening}
    };

    \node[stage] (stage4b) at (0,-8.39) {
        \textbf{Stage 4b: Cross-source semantic-duplicate screening}
    };

    \node[stage] (stage5) at (0,-10.17) {
        \textbf{Stage 5: Category-relevance assessment}
    };


    \node[branch] (low) at (-5.2,-12.07) {
        \textbf{Low category relevance}
    };

    \node[branch] (review) at (0,-12.07) {
        \textbf{Borderline relevance or}\\
        \textbf{high inter-model disagreement}
    };

    \node[branch] (retain) at (5.2,-12.07) {
        \textbf{Sufficient category relevance and}\\
        \textbf{inter-model agreement}
    };


    \node[stage, minimum width=4.5cm, text width=4.0cm] (stage6) at (-5.2,-13.82) {
        \textbf{Stage 6: Recategorization}
    };

    \node[stage, minimum width=4.5cm, text width=4.0cm] (stage7) at (0,-13.82) {
        \textbf{Stage 7: Expert review}
    };

    \node[terminal] (final) at (5.2,-13.82) {
        \textbf{Final dataset}
    };


    \draw[arrow] (src1.south) -- (-3.3,-1.04);
    \draw[arrow] (src2.south) -- (-1.1,-1.04);
    \draw[arrow] (src3.south) -- ( 1.1,-1.04);
    \draw[arrow] (src4.south) -- ( 3.3,-1.04);


    \draw[arrow] (-3.3,-2.00) -- (-3.3,-2.72);
    \draw[arrow] (-1.1,-2.00) -- (-1.1,-2.72);
    \draw[arrow] ( 1.1,-2.00) -- ( 1.1,-2.72);
    \draw[arrow] ( 3.3,-2.00) -- ( 3.3,-2.72);

    \draw[arrow] (-3.3,-3.68) -- (-3.3,-4.40);
    \draw[arrow] (-1.1,-3.68) -- (-1.1,-4.40);
    \draw[arrow] ( 1.1,-3.68) -- ( 1.1,-4.40);
    \draw[arrow] ( 3.3,-3.68) -- ( 3.3,-4.40);

    \draw[arrow] (-3.3,-5.36) -- (-3.3,-6.08);
    \draw[arrow] (-1.1,-5.36) -- (-1.1,-6.08);
    \draw[arrow] ( 1.1,-5.36) -- ( 1.1,-6.08);
    \draw[arrow] ( 3.3,-5.36) -- ( 3.3,-6.08);

    \draw[arrow] (-3.3,-7.04) -- (-3.3,-7.91);
    \draw[arrow] (-1.1,-7.04) -- (-1.1,-7.91);
    \draw[arrow] ( 1.1,-7.04) -- ( 1.1,-7.91);
    \draw[arrow] ( 3.3,-7.04) -- ( 3.3,-7.91);

    \draw[arrow] (stage4b.south) -- (stage5.north);


    \draw[arrow] (stage5.south) -- (0,-11.10) -- (-5.2,-11.10) -- (low.north);
    \draw[arrow] (stage5.south) -- (review.north);
    \draw[arrow] (stage5.south) -- (0,-11.10) -- ( 5.2,-11.10) -- (retain.north);


    \draw[arrow] (low.south) -- (stage6.north);
    \draw[arrow] (review.south) -- (stage7.north);
    \draw[arrow] (retain.south) -- (final.north);

    \draw[arrow]
        (stage6.west)
        -- (-8.0,-13.82)
        -- (-8.0,-10.17)
        -- (stage5.west);

    \draw[arrow] (stage7.east) -- (final.west);

    \end{tikzpicture}%
    }

    \caption{%
    Overview of the dataset construction workflow.
    }

    \label{fig:dataset-workflow}
\end{figure}

\textbf{Stage 1: Data sources and acquisition}

The dataset was assembled from four secondary biomedical text sources:
RadLex~\cite{rsna_radlex}, Radiology Objects in Context Version 2
(ROCOv2)~\cite{ruckert2023rocov2dataset, ruckert2024rocov2}, The POCUS
Atlas~\cite{pocusatlas}, and MIMIC-CXR~\cite{johnson2024mimiccxrdataset,johnson2019mimiccxr}.
Only textual content relevant to biomedical imaging was retained from each source; no image data were included in the dataset.

RadLex provided controlled radiology terminology, with candidate terms drawn from the Anatomical Entity, Imaging Observation, Imaging Specialty, and Imaging View branches. ROCOv2 supplied biomedical image captions
from the \texttt{test\_captions} and \texttt{valid\_captions} files. The POCUS Atlas dataset offered textual descriptions linked to point-of-care ultrasound examples. From the MIMIC-CXR dataset, \texttt{master\_sheet.csv} for Chest X-rays (EGD-CXR) dataset, version 1.0.0~\cite{karargyris2020egdcxr}, was used as an auxiliary index to identify the corresponding MIMIC-CXR reports for phrase extraction. 



\textbf{Stage 2: Phrase extraction and preliminary categorization}

We used a LLM to conduct phrase extraction and preliminary categorization. Each of the four sources was processed separately using the same structured extraction prompt. Qwen2.5:7B ~\cite{yang2024qwen25}, executed locally through Ollama version 0.32.1, extracted candidate phrases from textual sources of each dataset.

The prompt, as shown in the \textit{Supplementary Materials}, specified the extraction of concise, visually grounded phrases while excluding demographics, clinical history, administrative details, treatment recommendations, linguistic connectors, and other nonvisual content. Negative findings were excluded from the Pathology \& Disease Entity category, and anatomical structures used primarily as location references were assigned to Spatial Localization rather than Anatomy. Each core concept was assigned to one of the nine predefined semantic categories described in Table~\ref{tab:semantic_schema}, based on its primary explicit meaning.

For each input record (e.g., a full image capture or radiological report), the LLM returned a JSON object with nine
category fields. Each field contained one or more extracted phrases,
separated by semicolons, or an empty string if no relevant phrase was
found. The JSON responses were exported to Excel, and a source label was
added based on the source collection. The four resulting tables produced 115,587 candidate records with the fields `phrase', `category', and `source'. The four resulting tables remained separate at the end of this stage.

\textbf{Stage 3: Lexical-duplicate removal}

Lexical-duplicate removal was conducted independently within each source-specific dataset. Duplicate records were identified by direct string matching of the phrase text only, regardless of preliminary category assignment. When the same phrase appeared more than once within a source, only one instance with the appropriate categorization was retained based on the manual review of the first author (J.L.). Semantic comparison, stemming, lemmatization, and approximate matching were not applied at this stage. This procedure reduced the candidate dataset from 115,587 to 45,798 records.

\textbf{Stage 4: Semantic duplicate screening}

Semantic-duplicate screening was conducted in two sequential rounds (see Figure 1). During Round 1 (Stage 4a), the procedure was applied independently to each source-specific table to identify potential semantic duplicates from the same source. The source label for each retained phrase was maintained. During Round 2 (Stage 4b), the four source-specific results were merged, and the screening procedure was repeated on the combined dataset. Screening in two rounds facilitated the identification and review of potential semantic duplicates originating from different sources.

In both rounds, BERTScore F1~\cite{bertscore} was utilized to assess contextual semantic similarity between phrase pairs, using
\texttt{BERT-base-uncased}~\cite{devlin2019bert} as the underlying pretrained language model. Unlike methods that rely solely on identical words or character-level matches, BERTScore evaluates the contextual representations of tokens. This method was chosen because exact string matching only identifies phrases with identical text, while biomedical imaging phrases may express the same or closely related concepts using different wording, word order, grammatical forms, abbreviations, or varying levels of specificity. Conventional lexical-overlap measures may also assign low similarity to semantically related phrases that share few identical words. 

Phrase pairs achieving a BERTScore F1 of 0.70 or higher were designated as candidate semantic duplicates. This relatively inclusive threshold was selected to capture potentially equivalent expressions and minimize the number of unrelated pairs subjected to manual review. The first author (J.L.) manually reviewed all flagged pairs, evaluating both phrase meaning and preliminary category assignment.

For phrases in the same preliminary category, pairs were considered semantic duplicates only if both conveyed the same core concept. In these cases, the shorter or more general phrase was retained. If equivalent phrases came from different sources, the source label was assigned based on the following priority: RadLex, ROCOv2, POCUS, then CXR. This priority was used solely to ensure reproducible source assignment and did not represent a ranking of source quality or clinical importance. 

Highly similar phrases assigned to different preliminary categories were reviewed manually by the author J.L. to confirm the accuracy of their category assignments. Following this review, one of the existing phrases was selected for retention under the confirmed category, without changing its wording.

Following the two rounds of semantic-duplicate screening and manual review, 3,355 candidate phrases remained for subsequent LLM-based category-relevance assessment. All subsequent stages were conducted on the consolidated dataset, with the source label retained for each phrase.

\textbf{Stage 5: Assessment of Relevance by Independent Large Language Models}

Following the merged-dataset screening in Stage 4, Stage 5 further assesses the quality of the preliminary phrase categorization based on the consensus of three LLMs. Three LLMs, including GPT-5.6 Sol with the Light reasoning setting ~\cite{openai_gpt56}, Gemini 3.5 Flash ~\cite{google_gemini35}, and Qwen3.7-Plus with Thinking mode ~\cite{alibaba_qwen37}, independently evaluated each phrase using the category-specific prompt template detailed in the \textit{Supplementary Materials}. This evaluation framework was consistently applied across all nine semantic categories, incorporating category-specific definitions, inclusion and exclusion criteria, classification rules, and rating examples. Each LLM assigned an integer relevance rating ranging from 1 to 5, indicating no match to a direct and highly specific match, in accordance with the standardized rubric provided in Appendix B in the \textit{Supplementary Materials}. 


The arithmetic mean of the three LLM ratings was calculated for each phrase, yielding a phrase-level mean relevance score. These scores were then grouped by semantic category. For each category, the mean, first quartile ($Q_1$), median, and third quartile ($Q_3$) were computed. These summary statistics characterize the distribution of phrase-level mean scores, as shown in Table~\ref{tab:llm_rating_statistics}.

\begin{table}[htbp]
\centering
\caption{Distribution of phrase-level mean relevance ratings by semantic category}
\label{tab:llm_rating_statistics}
\small
\begin{tabular}{lcccc}
\toprule
\textbf{Semantic category} &
\textbf{Mean} &
\textbf{Q1} &
\textbf{Median} &
\textbf{Q3} \\
\midrule

Anatomy &
4.08 & 3.33 & 4.33 & 5.00 \\

Contrast \& Signal/Density &
3.92 & 3.67 & 4.00 & 4.33 \\

Imaging Modality &
4.05 & 4.00 & 4.33 & 4.67 \\

Measurement \& Geometry &
3.78 & 3.00 & 4.00 & 4.67 \\

Pathology \& Disease Entity &
4.09 & 3.67 & 4.33 & 4.67 \\

Shape \& Morphology &
3.96 & 3.33 & 4.33 & 4.67 \\

Spatial Localization &
3.67 & 3.33 & 4.00 & 4.00 \\

Texture \& Pattern &
3.89 & 3.33 & 4.33 & 5.00 \\

View \& Orientation &
4.36 & 4.33 & 4.67 & 5.00 \\

\bottomrule
\end{tabular}
\end{table}

Phrases with a mean relevance score below 3.00 were deemed insufficiently relevant to their preliminary category and were forwarded to Stage 6 for recategorization instead of immediate exclusion. Phrases with mean relevance scores between 3.00 (inclusive) and the category-specific $Q_1$ were classified as borderline cases and selected for expert review. Phrases with mean scores above $Q_1$ were retained unless substantial inter-model disagreement occurred, defined as a difference of at least 2 between the highest and lowest of the three LLM ratings. Phrases meeting this disagreement criterion were also selected for expert review.

Application of these criteria resulted in the identification of 562 phrases for Stage 7 review: 453 borderline phrases and 109 phrases with substantial inter-model disagreement.

\textbf{Stage 6: Re-categorization of low-rated phrases}

Phrases with a mean relevance score below 3.00 in their preliminary categories were provided a single opportunity for reassignment prior to exclusion. The same three LLMs utilized in Stage 5 independently reassessed each phrase using the Best-Category Selection Prompt, as detailed in the \textit{Supplementary Materials}. This prompt employed the same nine-category definitions and classification rules, requiring each model to select the most appropriate semantic category based on the phrase's primary explicit meaning.

In accordance with the single-label annotation scheme applied throughout the dataset, each phrase was assigned to only one semantic category. The original phrase text was maintained without splitting, rewriting, expanding, merging, or introducing unstated information. A new category was accepted only if at least two of the three LLMs selected the same best-fitting category. If this consensus category differed from the preliminary category, the phrase was reassigned once and returned to Stage 5 for a single category-relevance re-evaluation in the new category. The original source label was retained.

If at least two models selected the preliminary category as the best-fitting category, the phrase was excluded, as no more suitable alternative category was identified. If no category received agreement from at least two models, the phrase was not reassigned and was excluded from the dataset.

\textbf{Stage 7: Expert review}

A human expert (Y.X.), who had over 10 years of experience in medical imaging evaluated the 562 phrases identified in Stage 5 as borderline cases or as exhibiting substantial inter-model disagreement. The expert assessed phrase quality and category appropriateness, providing ratings and comments. Phrase quality was rated on a five-point Likert scale. Then,  a practicing gastroenterologist (C.M.) further inspected the ratings of Y.X. for necessary correction. Finally, only phrases rated 4 or 5 were retained, while those rated 1–3 were excluded. Category labels were revised according to the human expert ratings.

The retained phrases were merged with those that had previously passed quality checks in Stages 5 and 6. During final text cleanup, redundant parenthetical abbreviations were removed, and abbreviations were expanded using full forms identified in the original source texts or verified against standard biomedical terminology. The resulting consolidated corpus contained 2,750 phrases.

\section{LIMITATIONS}\label{limitations}

The dataset demonstrates unbalanced representation across its four source datasets, which vary in size, terminology, writing style, imaging modality, and clinical scope. Consequently, certain semantic categories, anatomical regions, imaging modalities, and common radiological findings are more extensively represented than rare findings or specialized imaging techniques. Furthermore, since the dataset reflects the terminology and reporting conventions of the selected sources, it may not comprehensively capture all clinical specialties, institutional language practices, imaging modalities, or emerging terminology. These imbalances at the source and category levels may affect downstream applications, such as model interpretation, concept-based retrieval, and cross-domain imaging comparisons.

Another limitation is that the dataset comprises textual phrases without associated medical images. Although these phrases were selected for their relevance to biomedical imaging, direct verification of image–phrase correspondence is not feasible for every entry.

\section{DECLARATION OF GENERATIVE AI AND AI-ASSISTED TECHNOLOGIES IN
THE MANUSCRIPT PREPARATION
PROCESS}\label{declaration-of-generative-ai-and-ai-assisted-technologies-in-the-manuscript-preparation-process}

During the preparation of this work, the authors used OpenAI ChatGPT to
assist with language refinement, structural revision, and improvement of
manuscript clarity. After using this tool, the authors reviewed,
verified, and edited all generated content and take full responsibility
for the content of the published article.

\section{ETHICS STATEMENT}\label{ethics-statement}

The authors have read and follow the ethical requirements for
publication in Data in Brief. This work does not involve human subjects,
animal experiments, or data collected from social media platforms.

\section{CRediT AUTHOR STATEMENT}\label{credit-author-statement}

\emph{Jiemin Liang: Conceptualization, Methodology, Software, Formal analysis, Writing – original draft, Writing – review \& editing; Corey Miller: Formal analysis, Writing – review \& editing; Yiming Xiao: Conceptualization, Supervision, Investigation, Writing – review \& editing.} 

\section{ACKNOWLEDGEMENTS}\label{acknowledgements}

\emph{We thank Dr. Leila Kosseim for her valuable discussion in evaluating the generated biomedical corpus and the writing of the manuscript. We acknowledge the support of the Natural Sciences and Engineering Research Council of Canada (RGPIN-2022-05100)}

\section{DECLARATION OF COMPETING
INTERESTS}\label{declaration-of-competing-interests}

The authors declare that they have no known competing financial
interests or personal relationships that could have appeared to
influence the work reported in this paper.


\renewcommand{\refname}{REFERENCES}


\clearpage
\setcounter{page}{1}

\appendix

\section*{APPENDICES}
\addcontentsline{toc}{section}{APPENDICES}

The numerical ordering of categories in the prompts is intended exclusively for presentation and output formatting purposes; it does not indicate any priority or hierarchy among the semantic categories.

\setcounter{secnumdepth}{1}
\setcounter{section}{0}
\renewcommand{\thesection}{\Alph{section}}

\counterwithin{equation}{section}
\counterwithin{table}{section}
\counterwithin{figure}{section}

\renewcommand{\theequation}{\thesection.\arabic{equation}}
\renewcommand{\thetable}{\thesection.\arabic{table}}
\renewcommand{\thefigure}{\thesection.\arabic{figure}}

\section{Phrase Extraction and Nine-Category Annotation Prompt}
\label{app:phrase-extraction}

The following prompt was used to extract concise biomedical
image-description phrases and assign them to the predefined
nine-category schema.

\promptinput{prompts/phrase_extraction_prompt.txt}


\section{LLM-Based Phrase Relevance Evaluation Prompt}
\label{app:llm-evaluation}

The following prompt was used by the large language model judges
to evaluate phrase relevance, visual grounding, category agreement,
and suitability for biomedical TextSpan alignment.

\promptinput{prompts/llm_relevance_evaluation_prompt.txt}


\clearpage
\section{Best-Category Selection Prompt}
\label{app:category-selection}

The following prompt was used to assign each phrase to exactly one
category from the nine-category schema.

\promptinput{prompts/best_category_selection_prompt.txt}

\end{document}